\documentclass[11pt,a4paper]{article}

\usepackage{amsmath,amssymb,bm}

\usepackage[margin=1in]{geometry}      % arXiv: 单倍行距、10-14pt、页边距 >= 1in
\usepackage[T1]{fontenc}
\usepackage{newtxtext,newtxmath}       % Times 风格（CV 惯例），arXiv 已预装
\usepackage{microtype}

\usepackage{graphicx}
\graphicspath{{figs/}}
\usepackage{booktabs}
\usepackage{multirow}
\usepackage[shortlabels]{enumitem}   % shortlabels: 支持 [(1)]、[a)] 这类旧式标签
\setlist[itemize]{leftmargin=1.4em,itemsep=1pt,topsep=2pt}
\setlist[enumerate]{leftmargin=1.4em,itemsep=1pt,topsep=2pt}
\usepackage{caption}
\usepackage{subcaption}
\usepackage{algorithm}       % \begin{algorithm} 浮动体
\usepackage{algpseudocode}   % 与补充材料统一用 algpseudocode，避免两套 algorithmic 冲突
\renewcommand{\algorithmicrequire}{\textbf{Require:}}
\renewcommand{\algorithmicensure}{\textbf{Ensure:}}
\newcommand{\REQUIRE}{\Require}
\newcommand{\ENSURE}{\Ensure}
\newcommand{\STATE}{\State}
\newcommand{\FOR}{\For}
\newcommand{\IF}{\If}

\newcommand{\ENDIF}{\EndIf}

\newcommand{\ENDFOR}{\EndFor}
\newcommand{\RETURN}{\Return}
\usepackage{float}           % 支持 [H] 强固定位置（补充材料的图需要）
\usepackage{xcolor}
\usepackage[numbers,sort&compress]{natbib}   % 数字引用 [1]、[1-3]，CV 惯例

\usepackage[colorlinks=true,
            linkcolor=blue!55!black,
            citecolor=green!45!black,
            urlcolor=blue!55!black,
            breaklinks=true]{hyperref}

\newif\ifwithsupp
\withsupptrue

\begin{document}

\title{\textbf{PLSS-UDA: Pseudo-Label Self-Selection for Unsupervised Domain Adaptive Image Deblurring}}

\author{%
  Jie Zhang\textsuperscript{1} \quad
  Sishi Zhu\textsuperscript{1} \quad
  Xiao Luo\textsuperscript{2} \quad
  Xuming He\textsuperscript{2} \quad
  Weijia Wen$^*$\textsuperscript{1}\\[4pt]
  \small\textsuperscript{1}The Hong Kong University of Science and Technology (Guangzhou), Guangzhou, China\\[2pt]
  \small\textsuperscript{2}The Hong Kong University of Science and Technology, Hong Kong, China\\[2pt]
  \small\texttt{jzhang151@connect.hkust-gz.edu.cn}\\[2pt]
}
\date{}
\maketitle

%-------------------------- 摘要 --------------------------
% 写法：150-250 词，顺序 = 问题 -> 现有缺陷 -> 我们的做法 -> 技术点 -> 量化结果
\begin{abstract}
\noindent
Deep learning has driven significant advances in image deblurring, yet mainstream supervised methods heavily rely on labeled paired data and suffer from severe domain shift, leading to poor generalization on unseen target domains. To address these challenges, we propose PLSS-UDA, a Mean Teacher-based framework for unsupervised domain-adaptive blind image deblurring. To the best of our knowledge, this is the first work to systematically apply Mean Teacher-based pseudo-labeling to cross-domain deblurring. Specifically, we adopt a Mean-Teacher architecture to generate reliable pseudo-labels for unlabeled target domain data, enabling progressive and robust refinement of deblurring outputs across different domains. We present two core technical innovations to facilitate effective cross-domain learning: First, the Pseudo-Label Self-Selection (PLSS) mechanism leverages no-reference image quality assessment to adaptively filter high-quality pseudo-labels for target domain. This mechanism effectively suppresses noisy pseudo-labels, stabilizes cross-domain training, and alleviates the ineffective learning problem caused by domain distribution discrepancies. Second, we propose an efficient luminance loss term to constrain the luminance consistency of restored images, which eliminates color distortion artifacts and guarantees visual quality stability for cross-domain deblurring results. Extensive experiments demonstrate that our proposed method (PLSS-UDA) achieves state-of-the-art quantitative and qualitative performance on multiple cross-domain benchmark settings.
\end{abstract}

\vspace{2pt}

%-------------------------- 1. 引言 --------------------------
\section{Introduction}
\label{sec:intro}

Image deblurring constitutes a fundamental yet challenging task, aimed at recovering sharp images from blurry ones \cite{cite_1,cite_2}. Beyond its pivotal role in image/video restoration tasks, it provides a reliable perceptual input for downstream tasks \cite{cite_3,cite_4} like object tracking \cite{cite_5,cite_6}, image super-resolution \cite{cite_7,cite_8}. The degradation process of blurred images can be mathematically modeled as:
\begin{equation}
	g(x,y)=f(x,y)*h(x,y)+n(x,y)
	\label{eq1}
\end{equation}
where $g(x,y)$,$f(x,y)$ and $n(x,y)$ denote the blurry image, sharp image, and additive noise respectively, $h(x,y)$ representing the blur kernel. Deblurring methodologies are fundamentally categorized as non-blind or blind based on the prior knowledge status of the blur kernel \cite{cite_9,cite_10}. Due to its broader practical utility in real-world imaging systems, blind image deblurring has emerged as a predominant research focus.

Blind image deblurring algorithms are broadly classified into two categories: \textit{(i)} blur kernel estimation \cite{cite_11,cite_12,cite_13, cite_14}, and \textit{(ii)} direct deblurred image generation \cite{cite_15,cite_16}. Early studies attempted to estimate uniform blur kernels using deep learning algorithms \cite{cite_11}. However, such kernels often fail to meet practical requirements. In contrast, non-uniform blur kernel estimation has attracted considerable research interest \cite{cite_12,cite_13}. UFPNet \cite{cite_21} propose to represent the field of motion blur kernels in a latent space by normalizing flows, and design CNNs to predict the latent codes instead of motion kernels. With advancements in deep learning, networks can directly generate high-quality deblurring image from blurry inputs. For instance, MLWNet \cite{cite_15} implemented Learnable Discrete Wavelet Transform for frequency-domain defect restoration, effectively recovering detailed texture patterns. These supervised approaches demonstrate state-of-the-art performance across benchmark datasets \cite{cite_22,cite_23}.

Supervised deblurring approaches face challenges in real-world applications due to the difficulty of obtaining realistic paired training data, leading to domain shift when applied to unseen scenarios. Recent unsupervised methods relax the requirement for aligned image pairs \cite{cite_17,cite_18}. \citet{cite_17} developed the Blur2Blur framework, which transfers complex real-world blur domains into analytically tractable blur domains using unpaired sharp and blurry images, demonstrating the potential of domain adaptation for deblurring.

Building upon these advances, we propose a novel unsupervised domain-adaptive blind image deblurring algorithm equipped with a pseudo-label self-selection mechanism \cite{cite_19,cite_20}, explicitly addressing both data scarcity and cross-domain distribution shift through domain adaptation techniques. Compared with GAN-based image restoration methods, our approach offers a simpler framework and significantly improved training stability. Domain‑adaptive deblurring faces two domain‑shift‑induced bottlenecks:(1) ineffective learning, where networks fail to sufficiently restore details, resulting in outputs that remain overly similar to input blurry images; and (2) color distortion, where recovered images deviate from the target domain's ground‑truth color distribution \cite{cite_24}. To address these issues, we devise two complementary strategies. First, we propose a Pseudo-Label Self-Selection (PLSS) mechanism that dynamically selects reliable supervisory signals to guide network optimization and mitigate ineffective learning. Second, we introduce a composite loss function, including a specialized Luminance Loss, to enforce color fidelity and suppress color distortion artifacts.

Our contributions are summarized as follows:
\begin{itemize}
	\item {We propose a novel unsupervised domain-adaptive blind image deblurring algorithm. By integrating Mean Teacher-based pseudo-labeling with a Pseudo-Label Self-Selection (PLSS) mechanism, our method tackles both the scarcity of paired training data and cross-domain distribution discrepancies, achieving stable training and fast convergence.}
	\item {To the best of our knowledge, this is the first work to systematically apply Mean Teacher-based pseudo-labeling to image deblurring under unsupervised domain adaptation, achieving state-of-the-art performance across multiple real-world benchmarks.}
	\item {The proposed PLSS mechanism filters high-quality pseudo-labels from the target domain, effectively stabilizing cross-domain training and suppressing error accumulation from distribution shift. In addition, we introduce a luminance consistency loss that enforces alignment of luminance and color distributions, substantially mitigating color distortion artifacts in cross-domain restoration.}
\end{itemize}
%-------------------------- 2. 相关工作 --------------------------
\section{Related Work}
\label{sec:related}

\subsection{Image Deblurring}

Recent advancements in supervised learning-based deblurring algorithms demonstrate remarkable progress in the field \cite{cite_25,cite_26,cite_27,cite_28,cite_29}. \citet{cite_25} investigated the architectural properties of Frequency Domain Transformers and proposed the FFTFormer, which achieved state-of-the-art deblurring performance ($PSNR=34.21$) on the GoPro Dataset. NAFNet \cite{cite_26} introduced a nonlinear activation-free network to streamline architectural frameworks for image restoration tasks. This approach achieves state-of-the-art performance across diverse benchmark evaluations while substantially reducing computational overhead. Supervised learning algorithms iteratively update network parameters through loss function optimization, progressively aligning model outputs with ground-truth labels to minimize prediction errors. However, acquiring large-scale paired datasets of authentic sharp and blurred images incurs substantial acquisition costs. To circumvent these data constraints and broaden algorithmic applicability, numerous unsupervised deblurring methods have consequently emerged \cite{cite_30,cite_31,cite_32,cite_33}. \citet{cite_30}, inspired by CycleGAN, proposed the MGUD framework. This method utilizes unpaired sharp and blurred images to perform reconstruction and re-blurring on blurred images, as well as blurring and reconstruction on sharp images, thereby enabling the network to achieve stable deblurring results. UAUDeblur \cite{cite_32} demonstrated that deconvolution using a misaligned blur kernel produces results exhibiting significant deviations (residual errors) from the ground-truth sharp image. To address this, they proposed a strategy based on the Alternating Minimization Algorithm. This approach iteratively computes and refines these residual errors, thereby driving the network output toward convergence with the true sharp state.

%-------------------------------------------------------------------------
\subsection{Pseudo-Labeling}

The pseudo-labeling technique \cite{cite_34,cite_35,cite_36,cite_45}, a well-established method in unsupervised learning, guides network training by deriving pseudo-labels. Particularly when integrated with the Mean Teacher framework \cite{cite_20}, it demonstrably enhances the generalization performance of unsupervised deep learning models. \citet{cite_34} leveraged teacher-generated pseudo-labels to guide the learning process of student networks in semantic segmentation, significantly improving cross-domain model performance for remote sensing (RS) imagery. Concurrently, \citet{cite_35} proposed an iterative mean-teacher framework. They implemented a confidence-based evaluation mechanism to filter and store high-quality pseudo-labels in a dynamically updated memory bank. This approach stabilizes the training process while improving model performance for image dehazing tasks.

%-------------------------- 3. 方法 --------------------------
\section{Method}
\label{sec:method}

The complete workflow of our proposed unsupervised domain-adaptive blind image deblurring algorithm is outlined in Algorithm \ref{alg:alg1} and overall framework of the algorithm is illustrated in Fig. \ref{fig:fig2}e.

\subsection{Generation of pseudo-labels}
Our framework employs a dual-network architecture (teacher and student network) where the student network shares parameters with the teacher network via exponential moving average (EMA):
\begin{equation}
	\theta_{tea}=\eta\theta_{tea}+(1-\eta)\theta_{stu}
	\label{eq2}
\end{equation}
where $\eta$ is momentum and $\eta\in(0,1)$. $\theta_{tea}$ and $\theta_{stu}$ denote the parameters of the teacher network and student network.

Let $x_S^i$ be the blurry image and $y_S^i$ is corresponding sharp image, with the source domain defined as $D_S=\{(x_S^i,y_S^i)|x_S^i\in\Re^{H\times W\times 3}, y_S^i \in \Re^{H \times W \times 3} \}_{i=1}^N$. The target domain is defined as $D_T=\{(x_T^i)|x_T^i \in \Re^{H \times W \times 3} \}_{i=1}^N$, where the sharp image $y_T^i$ remain unavailable. During training, $x_T^i$ is propagated through the teacher network to generate pseudo-label $y_{P-T}^i$. Then $(x_T^i,y_{P-T}^i)$ is combined with annotated samples $(x_S^i,y_S^i)$ to form a composite training set for optimizing the student network. As model parameters evolve during training, the teacher network produces increasingly accurate pseudo-labels, guiding the student network to generate more detailed and realistic images.

\subsection{Pseudo-Label Self-Selection mechanism}
Neural network predictions inevitably contain errors. This issue becomes particularly pronounced when erroneous predictions are used as labels for unannotated samples, which is a typical scenario in pseudo-labeling techniques. The presence of numerous unreliable pseudo-labels can disrupt the learning process of the student network, ultimately leading to a degradation in model performance. To address this, we introduce the Pseudo-Label Self-Selection mechanism with MANIQA \cite{cite_37}, a no-reference image quality assessment method where higher scores indicate superior image quality.  These learning mechanism effectively reduce the adverse impact of low-quality pseudo-labels during network training, thereby resolving the problem of ineffective model learning. 

During the pseudo-label learning process, we define the following label learning rules, where $S(I)$  denotes the MANIQA score for the image $I$  :

\begin{enumerate}[(1)]
	\item Unknown blurry image $y_T^i$ is forwarded to the teacher network for pseudo-labels generation only when $S(y_{T-pred}^i) > S(x_T^i)+\theta_1$,
	
	\item Pseudo-labels $label_{t,T}^i$ serve as effective supervision signals to guide student model optimization only when $S(label_{t,T}^i) > S(y_{T-pred}^i)+\theta_2$
\end{enumerate}

\begin{algorithm}[!h]
	\caption{Proposed Image Deblurring Algorithm.}
	\label{alg:alg1}
	\renewcommand{\algorithmicrequire}{\textbf{Input:}}
	\renewcommand{\algorithmicensure}{\textbf{Output:}}
	
	\begin{algorithmic}[1]
		\REQUIRE 
		Blurry images $x_S^i, x_T^i$; Sharp images $y_S^i$; 
		Student net $f_s$; Teacher net $f_t$; Baseline net $f_{\text{basic}}$; 
		Iterations $T$; Hyperparams $\omega_{1:4}, \theta_{1:2}$
		\ENSURE Trained student network $f_s$    %%output
		
		\FOR {each $i \in [0,T]$}
		\STATE $y_{S-pre}^i = f_s(x_S^i)$, $y_{T-pred}=f_s(x_T^i)$
		\STATE $L_{deblur1}=\omega_1 \times L_{PSNR}(y_{S-pred}^i,y_S^i)$
		\STATE $L_{color}=\omega_4 \times L_{Lumin}(y_{T-pred}^i,x_{T}^i)$
		\IF {$S(y_{T-pred}) > S(x_T^i) + \theta_1$}
		\STATE $label_T^i = f_t(x_T^i)$, $y_{T-basic}^i=f_{basic}(x_T^i)$
		\STATE $L_{content}=\omega_3 \times L1(y_{T-pred}^i,y_{T-basic}^i)$
		\IF {$S(label_T^i)>S(y_{T-pred})+\theta_2$}
		\STATE $L_{deblur2}=\omega_2 \times L_{PSNR}(y_{T-pred}^i,label_T^i)$
		\ENDIF
		\ENDIF
		\STATE $L_{total}=L_{deblur1}+L_{deblur2}+L_{content}+L_{color}$
		\STATE updata $f_s,f_t$
		\ENDFOR 
		\RETURN trained network $f_s$
	\end{algorithmic}
\end{algorithm}
\begin{figure}[!h]
	\centering
	\includegraphics[width=1\linewidth]{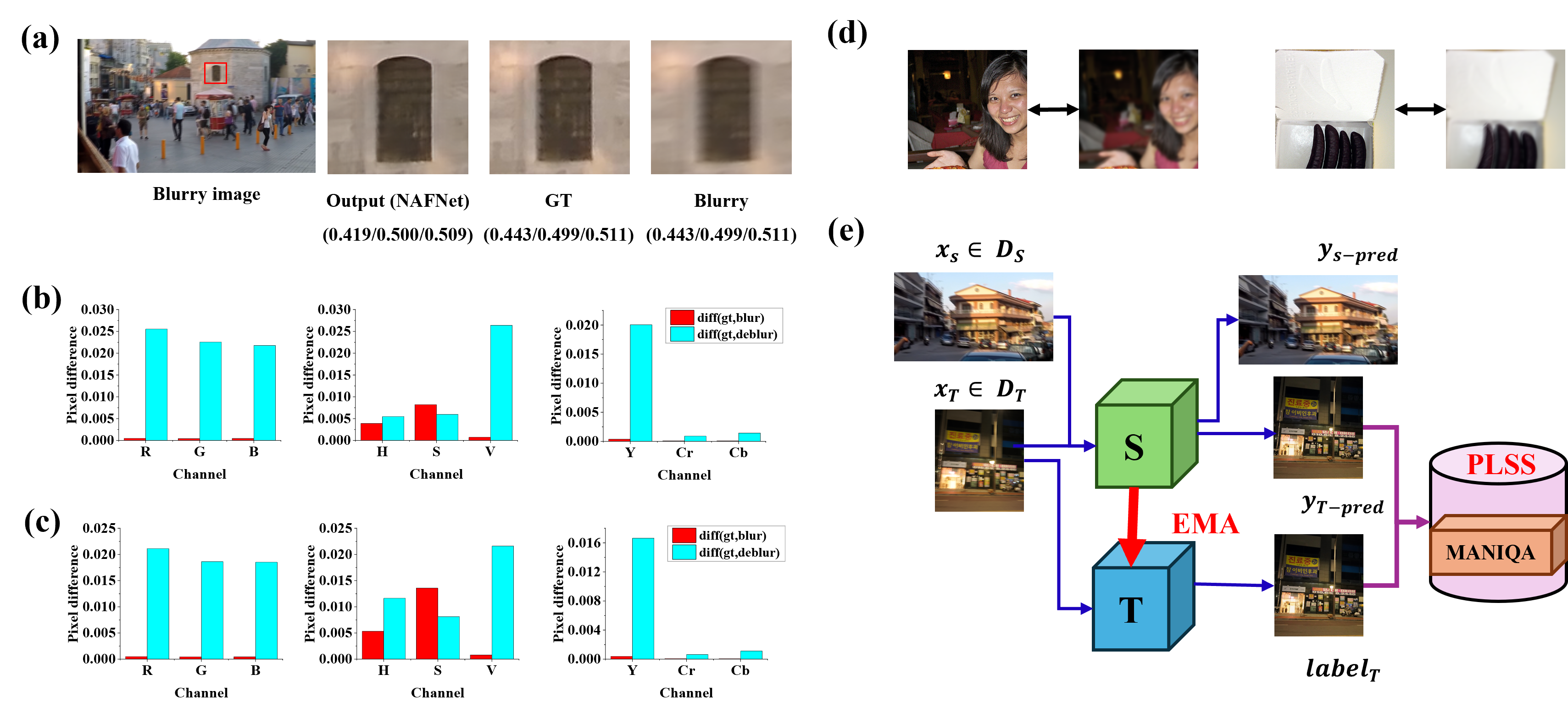}
	\caption{(a) Visual comparisons on GoPro dataset. The values below each image represent the average pixel values for the $Y$, $Cr$, and $Cb$ channels.(b) (c) The quantified perceptual differences across multiple color spaces on the GoPro and HIDE dataset. diff(gt,blur) = abs(mean($I_{gt}$)-mean($I_{blur}$)).(d) Image Visualization in Dataset A. (e) Pseudo-Label Self-Selection Deblurring (PLSS-UDA) framework. S block and T block denote student and teacher network.}
	\label{fig:fig2}
\end{figure}

\subsection{Luminance Constraint}
To minimize artifact generation, we first trained the student network on the source dataset to obtain pretrained weights. The pretrained student network is then applied to process the target dataset. Quantitative outcomes are visualized in Fig. \ref{fig:fig2}a. Experimental results revealed perceptible color distortion in reconstructed images compared to input samples. We quantified perceptual differences among blurred inputs, ground-truth, and reconstructed outputs across multiple color spaces. These comparative analyses are visualized in Fig. \ref{fig:fig2}b and Fig. \ref{fig:fig2}c . In the $YCrCb$ color space, ground-truth images and blurred images exhibit negligible differences, whereas significant discrepancies are observed in the Y channel between ground-truth and reconstructed images, with variations in the other channels being negligible. This observation motivates our core hypothesis: continuous minimization of Y-channel disparity between the reconstructed images and the blurred images inherently enforces convergence of the reconstructed image's color distribution toward that of ground-truth images. To ensure consistent color distribution stability during reconstruction, we propose a Luminance Loss function to constrain the network. The function is defined as follows:
\begin{equation}
	L_{Lumin}=(\overline{Y}_{(I_{blurry})}-\overline{Y}_{(I_{label})})^2
	\label{eq3}
\end{equation}

\begin{table}[!htbp]
	\caption{The comparison results on the GoPro and HIDE datasets. The asterisk (*) denotes supervised training on Train A.}
	\label{tab:table1a}
	\centering
      \resizebox{\textwidth}{!}{%
		\renewcommand\arraystretch{0.8}
		\setlength{\tabcolsep}{16pt}
		\begin{tabular}{@{}lcccccc@{}}
			\toprule
			& \multicolumn{3}{c}{\textbf{GoPro}} & \multicolumn{3}{c}{\textbf{HIDE}} \\
			\cmidrule(lr){2-4} \cmidrule(lr){5-7}
			\textbf{Method} & PSNR$\uparrow$ & SSIM$\uparrow$ & LPIPS$\downarrow$ & PSNR$\uparrow$ & SSIM$\uparrow$ & LPIPS$\downarrow$ \\
			\midrule
			Stripformer & 33.08 & 0.962 & 0.052 & 31.03 & 0.940 & 0.074 \\
			NAFNet & 33.69 & 0.967 & 0.052 & 31.86 & 0.949 & 0.063 \\
			\midrule
			CycleGAN & 22.54 & 0.720 & - & 21.81 & 0.690 & - \\
			UIDGAN & 23.56 & 0.738 & - & 22.70 & 0.715 & - \\
			FCLGAN & 25.04 & 0.843 & 0.198 & 23.36 & 0.779 & 0.245 \\
			\midrule
			Stripformer* & 24.17 & 0.860 & 0.150 & 23.69 & 0.830 & \textbf{0.163} \\
			NAFNet* & 24.73 & 0.867 & 0.153 & 24.19 & 0.829 & 0.168 \\
			\midrule
			PLSS-UDA (S*) & 25.42 & 0.863 & 0.155 & \textbf{25.14} & \textbf{0.842} & 0.194 \\
			PLSS-UDA (N*) & \textbf{25.67} & \textbf{0.868} & \textbf{0.147} & 24.86 & 0.834 & 0.199 \\
			\bottomrule
		\end{tabular}
}
\end{table}

\begin{table}[!htbp]
	\caption{The comparison results on the REDS dataset. The asterisk (*) denotes supervised training on Train A.}
	\label{tab:table1b}
	\centering
	\begin{tabular}{@{}lcccc@{}}
		\toprule
		\textbf{Method} & PSNR$\uparrow$ & SSIM$\uparrow$ & LPIPS$\downarrow$ \\
		\midrule
		Stripformer & 27.18 & 0.880 & 0.141 \\
		NAFNet & 29.09 & 0.867 & 0.177 \\
		\midrule
		FCLGAN & 25.63 & 0.817 & 0.208 \\
		\midrule
		Stripformer* & 24.21 & 0.816 & 0.208 \\
		NAFNet* & 24.72 & 0.830 & 0.204 \\
		\midrule
		PLSS-UDA (S*) & \textbf{26.05} & \textbf{0.843} & 0.209 \\
		PLSS-UDA (N*) & 25.40 & 0.839 & \textbf{0.201} \\
		\bottomrule
	\end{tabular}
\end{table}

\begin{table}[!htbp]
	\caption{Comparison of different methods on ReaBlur dataset. NAFNet (GoPro) denotes the NAFNet model pre-trained on the GoPro dataset.}
	\label{tab:table2a}
	\centering
	\begin{tabular}{lccc}
		\toprule
		\textbf{Method} & \textbf{ReaBlur-R} & \textbf{ReaBlur-J} & \textbf{Average} \\
		\midrule
		NAFNet (GoPro) & 35.97/0.951 & 28.32/0.857 & 32.15/0.904 \\
		UDA-Deblur & \textbf{36.08}/\textbf{0.953} & 28.56/0.868 & 32.32/0.911 \\
		PLSS-UDA (ours) & 36.01/0.951 & \textbf{29.33}/\textbf{0.887} & \textbf{32.67}/\textbf{0.919} \\
		\bottomrule
	\end{tabular}
\end{table}

\begin{table}[!htbp]
	\caption{Comparison of different methods on REDS and RSBlur datasets.}
	\label{tab:table2b}
	\centering
	\begin{tabular}{lccc}
		\toprule
		\textbf{Method} & \textbf{REDS} & \textbf{RSBlur} & \textbf{Average} \\
		\midrule
		NAFNet (GoPro) & 26.65/0.871 & 21.85/0.635 & 24.25/0.753 \\
		Blur2Blur & \textbf{28.11}/0.893 & 29.00/0.857 & 28.56/0.875 \\
		PLSS-UDA (ours) & 27.95/\textbf{0.895} & \textbf{31.75}/\textbf{0.865} & \textbf{29.85}/\textbf{0.880} \\
		\bottomrule
	\end{tabular}
\end{table}

\begin{figure}[!h]
	\centering
	\includegraphics[width=1\linewidth]{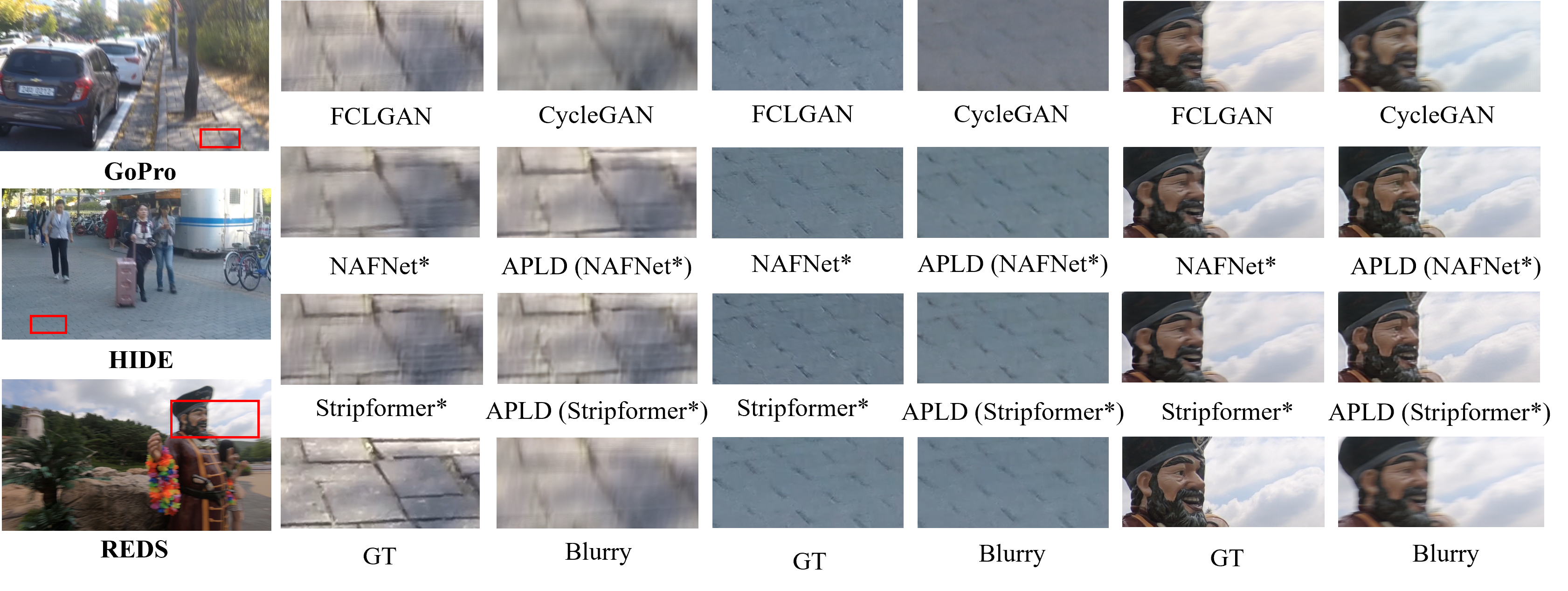}
	\caption{Visual comparisons on various datasets. The asterisk (*) denotes that the model underwent supervised training on Train A. PLSS-UDA is the proposed method.}
	\label{fig:fig3}
\end{figure}

\begin{figure}[!h]
	\centering
	\includegraphics[width=1\linewidth]{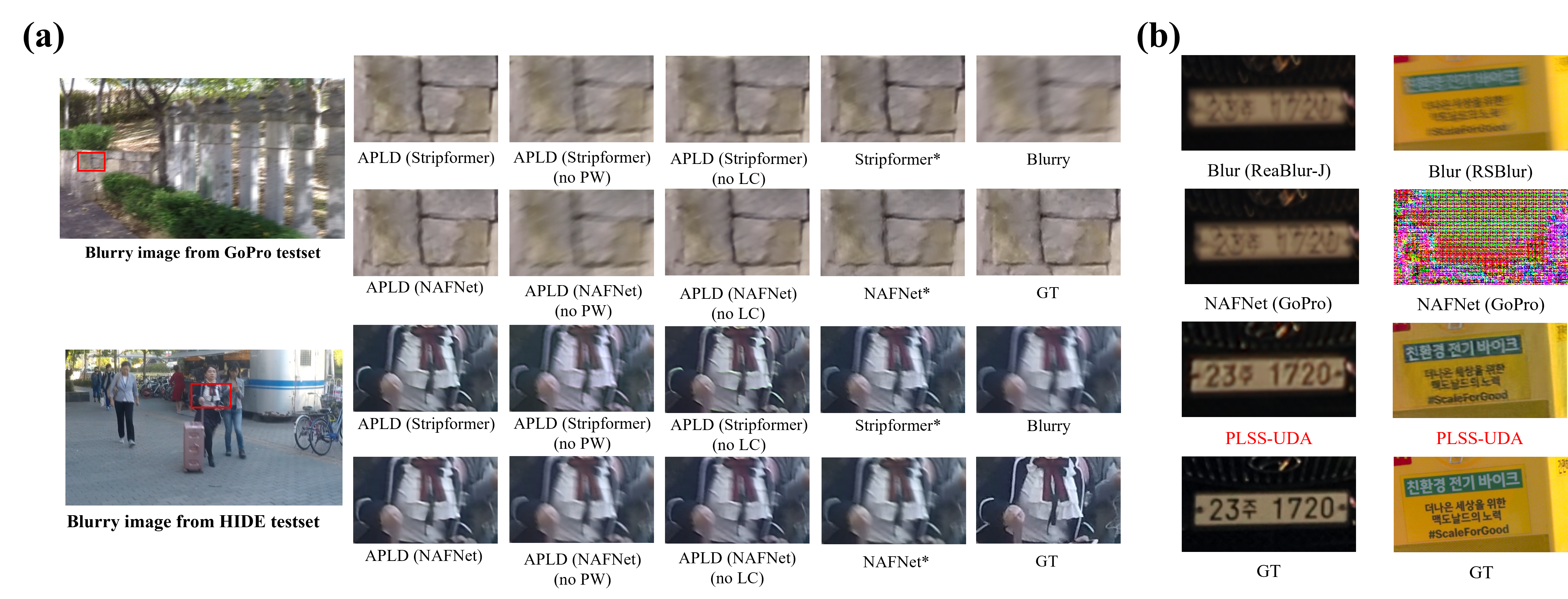}
	\caption{(a) Visualization of Ablation Study on the GoPro and HIDE Dataset. PW indicate Pretrained Weight and LC indicate Luminance Constraint. (b) Visual comparisons of different deblurring methods. PLSS-UDA is the proposed method.}
	\label{fig:fig7}
\end{figure}

\begin{table}[!htbp]
	\caption{Deblurring Performance under Cross-Dataset Conditions (Train vs Test). The asterisk (*) denotes that the model underwent supervised training on Train A.}
	\label{tab:table2}
	\centering
	\resizebox{\textwidth}{!}{%
		\renewcommand\arraystretch{1}
		\setlength{\tabcolsep}{12pt}
		\begin{tabular}{@{}c c c c c @{}}
			\toprule
			\multirow{2}{*}{\textbf{Method}} & \multirow{2}{*}{\shortstack{\textbf{Unpaired}\\\textbf{Dataset}}} & \textbf{GoPro} & \textbf{HIDE} & \textbf{REDS} \\
			& & \textbf{(Testing Dataset)} & \textbf{(Testing Dataset)} & \textbf{(Testing Dataset)} \\
			\midrule
			\multirow{3}{*}{PLSS-UDA (S*)} & GoPro & 25.42/0.863/\textbf{0.155} & 24.47/0.839/\textbf{0.168} & 24.51/0.827/\textbf{0.201} \\
			& HIDE & \textbf{25.66}/\textbf{0.866}/0.175 & \textbf{25.14}/\textbf{0.842}/0.194 & 25.34/0.831/0.221 \\
			& REDS & 25.26/0.867/0.177 & 24.57/0.832/0.202 & \textbf{26.05}/\textbf{0.843}/0.209 \\
			\midrule 
			\multirow{3}{*}{PLSS-UDA (N*)} & GoPro & \textbf{25.67}/\textbf{0.868}/\textbf{0.147} & \textbf{25.16}/\textbf{0.837}/\textbf{0.163} & 25.02/0.836/\textbf{0.198} \\
			& HIDE & 25.42/0.861/0.171 & 24.86/0.834/0.199 & \textbf{25.63}/0.837/0.221 \\
			& REDS & 24.72/0.858/0.184 & 24.23/0.827/0.209 & 25.40/\textbf{0.839}/0.201 \\
			\bottomrule
		\end{tabular}%
	}
\end{table}

\begin{table}[!htbp]
	\caption{Ablation study on the Pretrained weights and Luminance Constraint. The asterisk (*) denotes that the model underwent supervised training on Train A.}
	\label{tab:table3}
	\centering
	\resizebox{\textwidth}{!}{%
		\renewcommand{\arraystretch}{1}
		\setlength{\tabcolsep}{12pt}
		\begin{tabular}{@{}ccccc@{}}
			\toprule
			\textbf{Method} & \shortstack{\textbf{Pretrained}\\\textbf{Weight}} & \shortstack{\textbf{Luminance}\\\textbf{Constraint}} & \textbf{GoPro} & \textbf{HIDE} \\
			\midrule
			\multirow{4}{*}{PLSS-UDA (N*)} 
			& \checkmark & $\times$ & 24.60/0.867/0.154 & 24.26/0.826/0.205 \\
			& $\times$ & \checkmark & 25.29/0.847/0.212 & 23.03/0.775/0.280 \\
			& $\times$ & $\times$ & 25.09/0.854/0.214 & 23.68/0.802/0.261 \\
			& \checkmark & \checkmark & \textbf{25.67}/\textbf{0.868}/\textbf{0.147} & \textbf{24.86}/\textbf{0.834}/\textbf{0.199} \\
			\midrule
			\multirow{4}{*}{PLSS-UDA (S*)} 
			& \checkmark & $\times$ & 25.04/\textbf{0.869}/0.158 & 24.42/\textbf{0.845}/0.198 \\
			& $\times$ & \checkmark & \textbf{25.48}/0.856/0.221 & 23.73/0.800/0.293 \\
			& $\times$ & $\times$ & 25.41/0.855/0.216 & 23.74/0.800/0.289 \\
			& \checkmark & \checkmark & 25.42/0.863/\textbf{0.155} & \textbf{25.14}/0.842/\textbf{0.194} \\
			\bottomrule
		\end{tabular}%
	}
\end{table}

\begin{table}[!h]
	\caption{Performance Comparison under different teacher model update frequencies. The asterisk (*) denotes that the model underwent supervised training on Train A.}
	\label{tab:tabel4}
	\centering
	\renewcommand{\arraystretch}{1.1} % 行高倍数，1默认，1.5加宽，0.8压缩
	\setlength{\tabcolsep}{4pt}       % 列之间空白宽度，默认6pt，调小列变窄
	\begin{tabular}{@{}cccc@{}}
		\toprule
		\textbf{Method} & \textbf{Update Frequency} & \textbf{GoPro} & \textbf{HIDE} \\
	
		\midrule
		\multirow{3}{*}{PLSS-UDA (N*)} & every iteration & 25.67/0.868/0.147 & 24.86/0.834/0.199\\
		& every two iterations & 25.53/0.862/0.153 & 24.93/0.831/0.195\\
		& every three iterations & \textbf{25.91}/\textbf{0.872}/\textbf{0.146} & \textbf{24.96}/\textbf{0.834}/\textbf{0.185}\\
		\midrule
		\multirow{3}{*}{PLSS-UDA (S*)} & every iteration & \textbf{25.42}/\textbf{0.863}/0.155 & 25.14/\textbf{0.842}/\textbf{0.194} \\
		& every two iterations & 25.26/0.858/0.168 & 25.00/0.845/0.187 \\
		& every three iterations & 25.32/0.857/\textbf{0.151} & \textbf{25.19}/0.841/0.198\\
		\bottomrule
	\end{tabular}
\end{table}

\begin{table}[!htbp]
	\caption{Ablation study on the PLSS mechanism. Experiments are conducted on the GoPro dataset. Baseline excludes the PLSS mechanism, see supplementary material for details.}
	\label{tab:table5}
	\centering
	\renewcommand{\arraystretch}{1.1}
	\setlength{\tabcolsep}{4pt}
	\begin{tabular}{@{}ccc@{}}
		\toprule
		$\bm{(\theta_1,\theta_2)}$ & \textbf{PLSS-UDA (N*)} & \textbf{PLSS-UDA (S*)} \\
		\midrule
		$(0.00,0.00)$ & 25.16/0.873/0.152 & 25.02/0.868/0.158 \\
		$(0.00,0.01)$ & 25.86/0.871/0.148 & 25.12/0.859/0.153 \\
		$(0.00,0.02)$ & 25.91/0.872/0.146 & 25.32/0.857/0.151 \\
		$(0.00,0.03)$ & \textbf{25.97}/0.873/0.140 & 25.23/0.857/0.150 \\
		$(0.01,0.01)$ & 25.91/\textbf{0.873}/0.147 & 25.22/\textbf{0.866}/0.155  \\
		Baseline & 25.23/0.873/0.157 & 24.87/0.869/0.158  \\
		\bottomrule
	\end{tabular}
\end{table}

%-------------------------- 4. 实验 --------------------------
\subsection{Experiment results}
\textbf{Quantitative comparison.} Table \ref{tab:table1a} and Table \ref{tab:table1b}  reports quantitative results of different deblurring methods on the GoPro, HIDE and REDS datasets. As observed, our proposed method outperforms all competing unsupervised deblurring algorithms across all benchmarks. Equipping student networks with our unsupervised training pipeline substantially boosts restoration accuracy: the average PSNR rises by roughly 1 dB, accompanied by prominent SSIM improvements. Such consistent performance improvements effectively verify the effectiveness of our designed framework.

Table \ref{tab:table2a} and Table \ref{tab:table2b} presents quantitative results of different unsupervised domain adaptation deblurring methods. Our approach achieves competitive deblurring performance on diverse datasets. On RSBlur, our method improves the PSNR by 2.95 dB relative to Blur2Blur, while it outperforms UDA-Deblur by 0.77 dB on RealBlurJ. For the average PSNR , our method exceeds UDA-Deblur and Blur2Blur by 0.35 dB and 1.29 dB, respectively. Visualization Results can be found in Fig. \ref{fig:fig3}b.

Table \ref{tab:table2} present cross-dataset validation results. Notably, even when trained and tested on distinct public datasets with substantial domain shifts (e.g., GoPro → REDS), our model achieves consistent deblurring results.

\textbf{Visual comparison.} As shown in Fig. \ref{fig:fig3}a. we present a comparative analysis of visual deblurring performance on the GoPro, HIDE, and REDS datasets. The CycleGAN and FCLGAN exhibits significant limitations: it delivers suboptimal deblurring, leaving noticeable motion blur artifacts while introducing substantial color distortion. The results from Stripformer* and NAFNet* exhibit excessive sharpening frequently introduces new artifacts, subsequently degrading the overall image quality. In contrast, the proposed model successfully addresses these shortcomings by robustly handling a variety of complex blur scenarios—precisely restoring image details for superior reconstruction quality while maintaining color fidelity in the output.

\subsection{Ablation Study}
\textbf{Impact of Pre-trained Weights.} Pre-training NAFNet and Stripformer is of critical importance, as shown in Table \ref{tab:table3}. The pre-trained models effectively suppress artifacts and unstructured interference, as visualized in Fig. \ref{fig:fig7}a, significantly enhancing deblurring output quality.

\textbf{Impact of Luminance Constraint.} As demonstrated in Fig. \ref{fig:fig7}a , the absence of Luminance Constraint (LC) results in conspicuous color shifts along the edges of white patches during image reconstruction. The proposed brightness constraint mechanism effectively mitigates this artifact (as shown in Table \ref{tab:table3}), yielding a substantial improvement in Peak Signal-to-Noise Ratio (PSNR). 

\textbf{Impact of PLSS mechanism.} As shown in Table \ref{tab:table5}, compared with the Baseline Algorithm (without the PLSS mechanism), the PLSS-embedded network achieves significant improvement, with PLSS-UDA (NAFNet*) attaining a maximum 0.74 dB PSNR gain, validating the PLSS mechanism’s effectiveness. Furthermore, the experimental results under different $(\theta_1,\theta_2)$ parameter configurations reveal that the PLSS mechanism exhibits no obvious parameter sensitivity, and it can stably improve the deblurring performance across various parameter combinations, which further corroborates the robustness and practicability of the proposed mechanism.

\textbf{Impact of Teacher Network Update Frequency.} The parameter update strategy of the teacher network directly impacts model performance. We conduct comparative experiments by controlling the weight update frequency, with results shown in Table \ref{tab:tabel4}. In practice, the influence of update frequency on model performance is not particularly significant.

%-------------------------- 5. 结论 --------------------------
\section{Conclusion}
\label{sec:concl}

In this work, we propose PLSS-UDA, a novel unsupervised domain adaptation framework for real-world image deblurring. The proposed PLSS module dynamically selects high-quality pseudo-labels to facilitate effective model training and mitigate interference from unreliable pseudo-label samples. Meanwhile, the introduced luminance constraint preserves consistent color fidelity and favorable reconstruction accuracy without introducing excessive computational overhead. Extensive cross-dataset evaluations on multiple standard benchmarks demonstrate that our method achieves competitive state-of-the-art deblurring performance.

%-------------------------- 致谢 --------------------------
% 注意：若论文同时在双盲评审中，先删掉具体姓名再上 arXiv
\section*{Acknowledgments}
The authors thanks KAIJA OPTICS and Wave Functional Metamaterial Research Facility (WFMRF) in the Hong Kong University of Science and Technology (Guangzhou) for instrumental and technical support.

%-------------------------- 参考文献 --------------------------
\bibliographystyle{unsrtnat}
\bibliography{references}

%-------------------------- 附录：补充材料正文 --------------------------
% \withsupptrue  -> supp_body.tex 并入主 PDF（一份搞定，推荐 arXiv 用这个）
% \withsuppfalse -> 正文单独成册，补充材料另出 PDF
\ifwithsupp
  \appendix
  % =====================================================================
% 补充材料正文片段（无导言区、无 document 环境）
% 被两处 \input 复用：
%   1) main.tex 末尾  \appendix \input{supp_body}   -> 并入主 PDF
%   2) supplementary.tex                             -> 独立补充材料 PDF
% 只在这里写 \section / figure / table，不要写 \documentclass 和 \begin{document}
% =====================================================================
\section{Supplementary Materials}

% Main text
\subsection{Experimental Parameter Settings}
Our training pipeline comprises two distinct stages. The first stage employs supervised learning, adhering to the experimental configuration outlined in \citep{cite_26}. We utilized a batch size of 16 and trained for a total of 200,000 iterations. The second stage involves semi-supervised learning, maintaining the same foundational setup as described in \citep{cite_26}. Detailed hyperparameter settings for this stage are provided in Table \ref{tab:tab1} and Table \ref{tab:tab2}. All experiments were conducted on H20-NVLink(96GB).

\begin{table}[H]
	\caption{Parameter Settings During Training.}
	\label{tab:tab1}
	\centering
	\begin{tabular}{@{}cccc@{}}
		\toprule
		Method & epoch & Batch size & Patch size \\
		\midrule
		APLD (NAFNet*) & \multirow{2}{*}{45} & 24 & \multirow{2}{*}{224}\\
		APLD (Stripformer*) &  & 12 & \\
		
		\bottomrule
	\end{tabular}
\end{table}

\begin{table}[H]
	\caption{Parameter Settings During Training.}
	\label{tab:tab2}
	\centering
	\begin{tabular}{@{}cccc@{}}
		\toprule
		Method & EMA weight & $\theta_1$/$\theta_2$ & $\omega_1$/$\omega_2$/$\omega_3$/$\omega_4$\\
		\midrule
		APLD (NAFNet*) & \multirow{2}{*}{0.998} &  \multirow{2}{*}{0/0.02} & \multirow{2}{*}{1/1/10/0.02}\\
		APLD (Stripformer*) &  &  & \\
		
		\bottomrule
	\end{tabular}
\end{table}

\subsection{Additional Algorithm Details}

\begin{algorithm}[h]
	\caption{Baseline Image Deblurring Algorithm.}
	\label{alg:alg2}
	\renewcommand{\algorithmicrequire}{\textbf{Input:}}
	\renewcommand{\algorithmicensure}{\textbf{Output:}}
	
	\begin{algorithmic}[1]
		\REQUIRE 
		Blurry images $x_S^i, x_T^i$; \newline  % 换行分隔输入项，提升可读性
		Pretrained student network $f_s$; \newline
		Teacher network $f_t = \text{deepcopy}(f_s)$; \newline
		Baseline network $f_{\text{basic}} = \text{deepcopy}(f_s)$; \newline
		Total training iterations $T$; \newline
		Hyperparameters $\omega_1, \omega_2, \omega_3, \omega_4$;
		\ENSURE Trained student network $f_s$    %%output
		
		\FOR {each $i \in [0,T]$}
		\STATE $y_{S-pre}^i = f_s(x_S^i)$, $y_{T-pred}=f_s(x_T^i)$
		\STATE $L_{deblur1}=\omega_1 \times L_{PSNR}(y_{S-pred}^i,y_S^i)$
		\STATE $L_{color}=\omega_4 \times L_{Lumin}(y_{T-pred}^i,x_{T}^i)$
		\STATE $L_{deblur2}=\omega_2 \times L_{PSNR}(y_{T-pred}^i,label_T^i)$
		\STATE $L_{content}=\omega_3 \times L1(y_{T-pred}^i,label_T^i)$
		\STATE $L_{total}=L_{deblur1}+L_{deblur2}+L_{content}+L_{color}$
		\STATE updata $f_s,f_t$
		\ENDFOR 
		\RETURN trained network $f_s$
	\end{algorithmic}
\end{algorithm}

\subsection{More Visual Comparison Results}
We provide additional visual comparisons on benchmark datasets in Fig. \ref{fig:fig10}, Fig. \ref{fig:fig11}, Fig. \ref{fig:fig12},Fig. \ref{fig:fig13},Fig. \ref{fig:fig14},Fig. \ref{fig:fig15}.

\begin{figure}[H]
	\centering
	\includegraphics[width=1\linewidth]{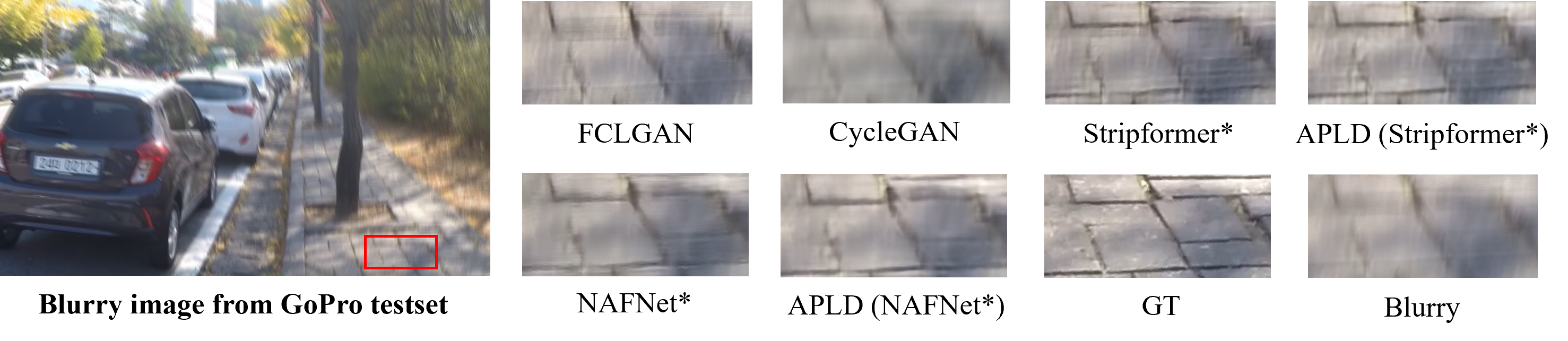}
	\caption{Visual comparisons on the GoPro dataset. The asterisk (*) denotes that the model underwent supervised training on Train A.}
	\label{fig:fig10}
\end{figure}

\begin{figure}[H]
	\centering
	\includegraphics[width=1\linewidth]{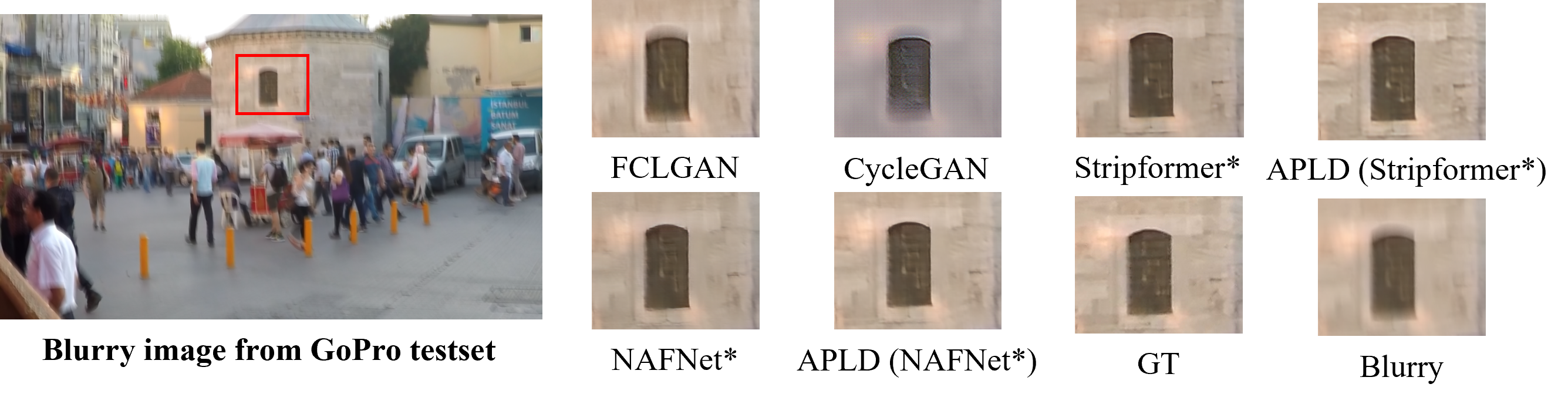}
	\caption{Visual comparisons on the GoPro dataset. The asterisk (*) denotes that the model underwent supervised training on Train A.}
	\label{fig:fig11}
\end{figure}

\begin{figure}[H]
	\centering
	\includegraphics[width=1\linewidth]{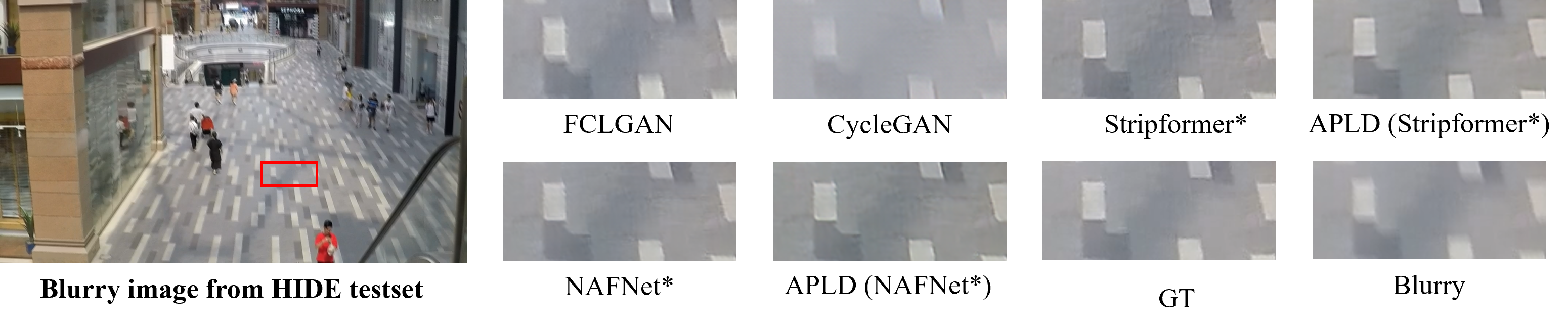}
	\caption{Visual comparisons on the HIDE dataset. The asterisk (*) denotes that the model underwent supervised training on Train A.}
	\label{fig:fig12}
\end{figure}

\begin{figure}[H]
	\centering
	\includegraphics[width=1\linewidth]{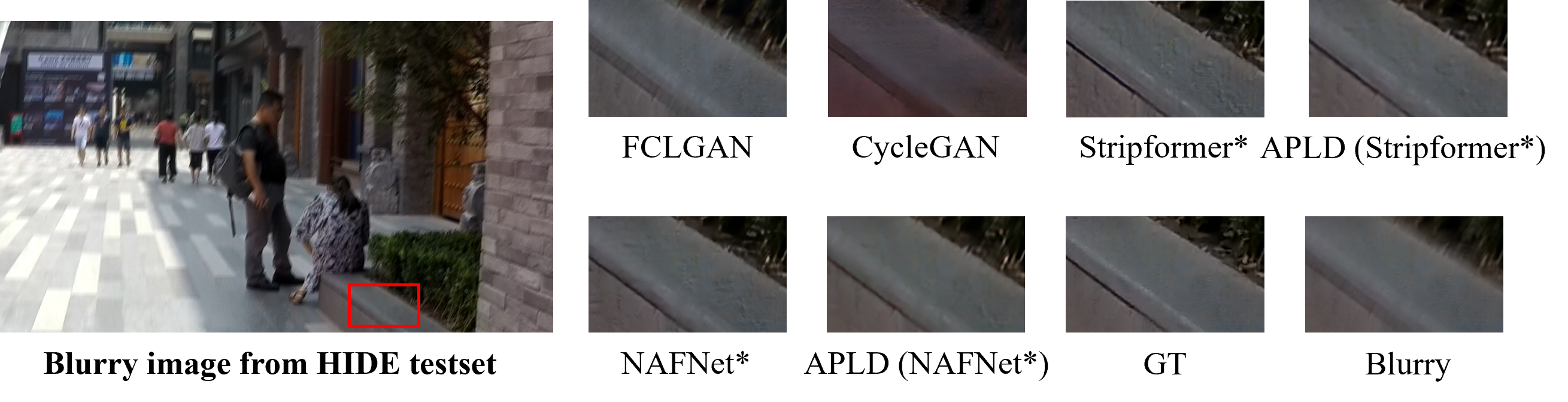}
	\caption{Visual comparisons on the HIDE dataset. The asterisk (*) denotes that the model underwent supervised training on Train A.}
	\label{fig:fig13}
\end{figure}

\begin{figure}[H]
	\centering
	\includegraphics[width=1\linewidth]{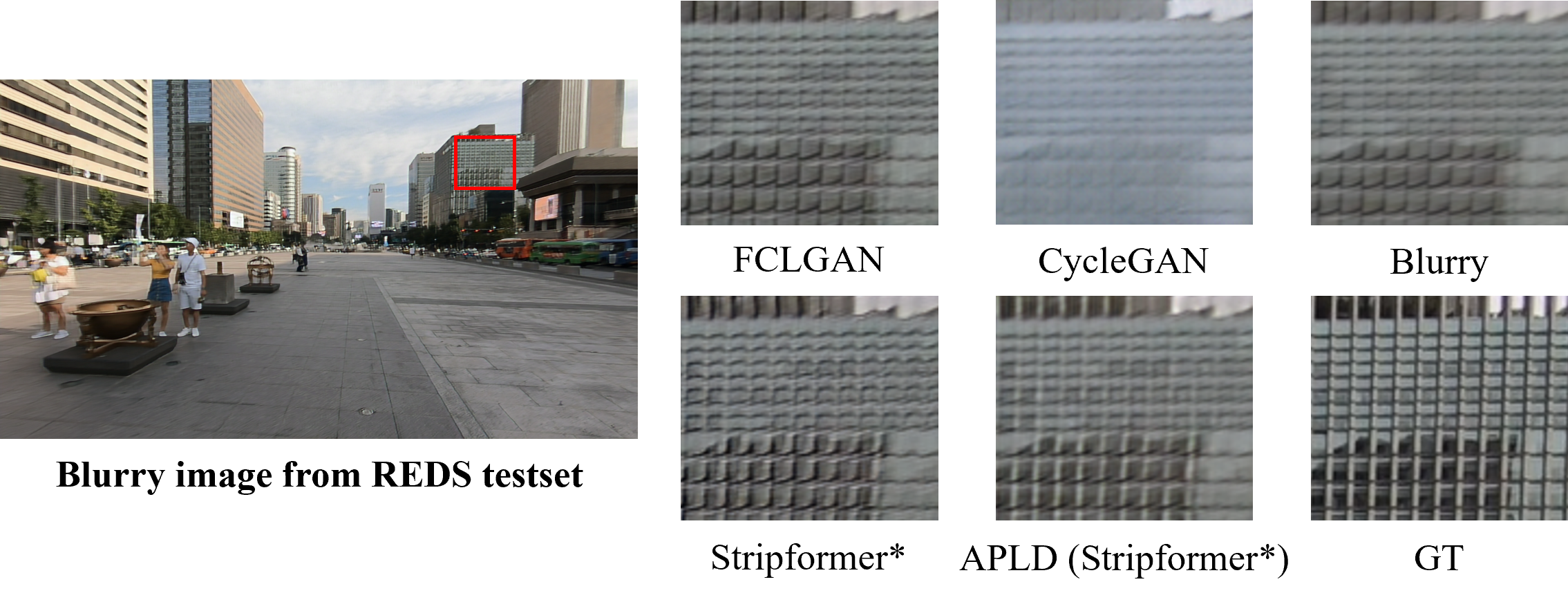}
	\caption{Visual comparisons on the REDS dataset.The asterisk (*) denotes that the model underwent supervised training on Train A.}
	\label{fig:fig14}
\end{figure}

\begin{figure}[H]
	\centering
	\includegraphics[width=1\linewidth]{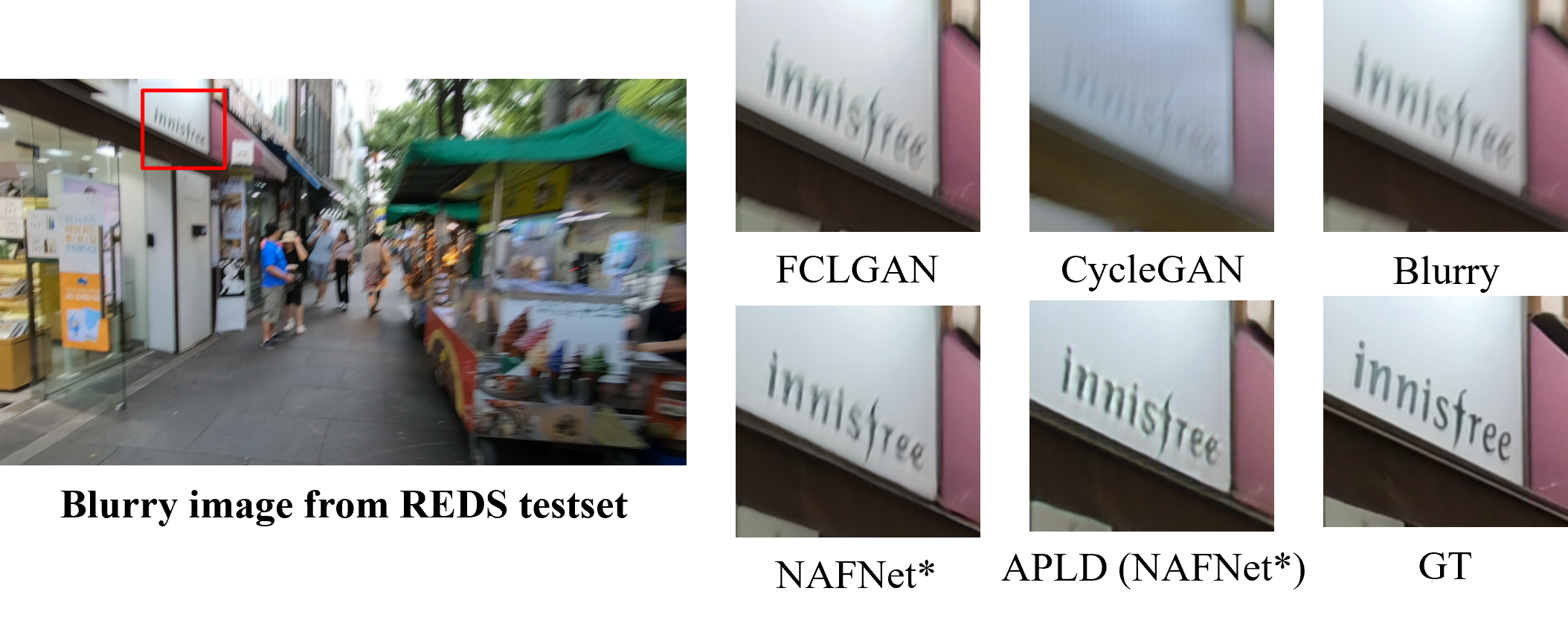}
	\caption{Visual comparisons on the REDS dataset. The asterisk (*) denotes that the model underwent supervised training on Train A.}
	\label{fig:fig15}
\end{figure}

\subsection{More Visualization of Ablation Study}
We provide additional visual ablation study on benchmark datasets in Fig. \ref{fig:fig16}, Fig. \ref{fig:fig17}, Fig. \ref{fig:fig18},Fig. \ref{fig:fig19},Fig. \ref{fig:fig20},Fig. \ref{fig:fig21}.

\begin{figure}[H]
	\centering
	\includegraphics[width=1\linewidth]{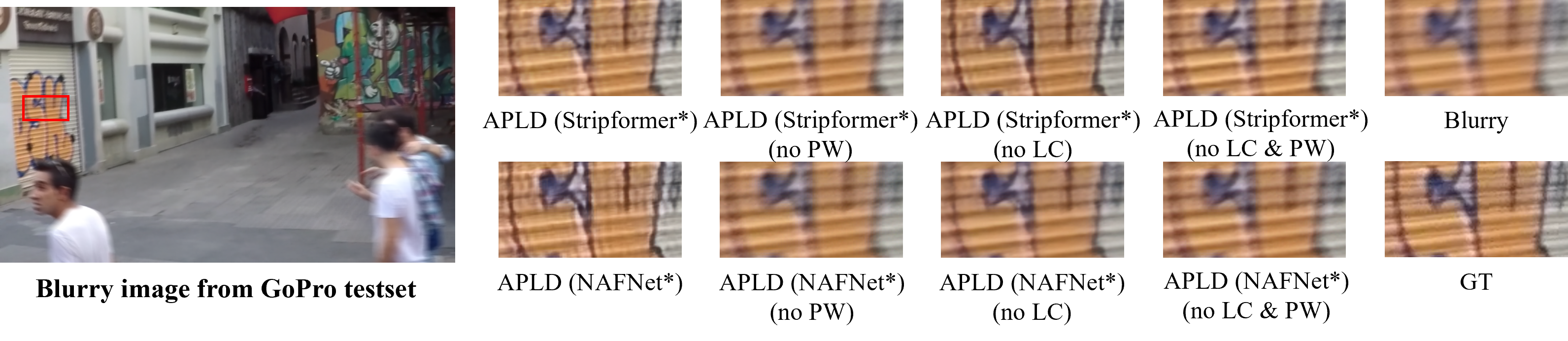}
	\caption{Visualization of Ablation Study on the GoPro Dataset. PW indicate Pretrained Weight and LC indicate Luminance Constraint.}
	\label{fig:fig16}
\end{figure}

\begin{figure}[H]
	\centering
	\includegraphics[width=1\linewidth]{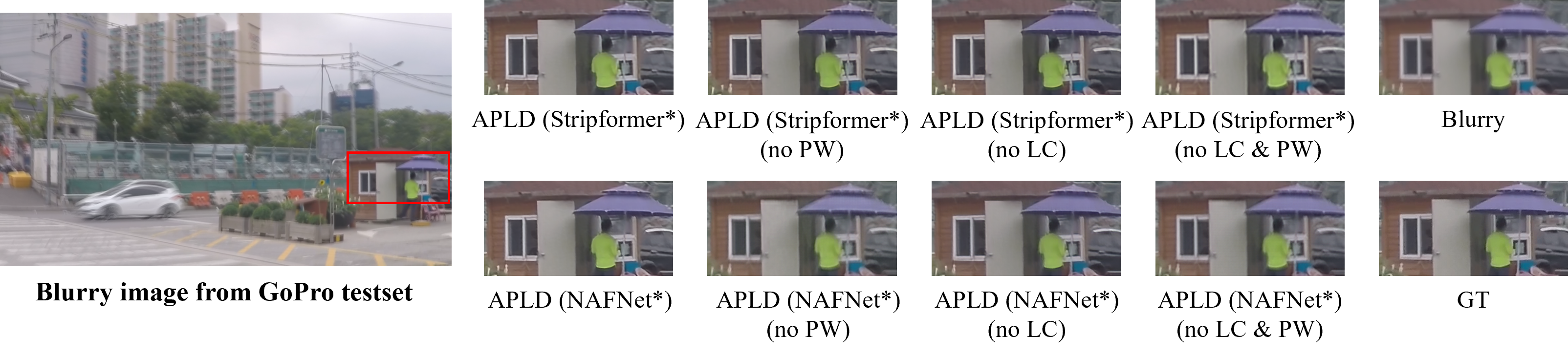}
	\caption{Visualization of Ablation Study on the GoPro Dataset. PW indicate Pretrained Weight and LC indicate Luminance Constraint.}
	\label{fig:fig17}
\end{figure}

\begin{figure}[H]
	\centering
	\includegraphics[width=1\linewidth]{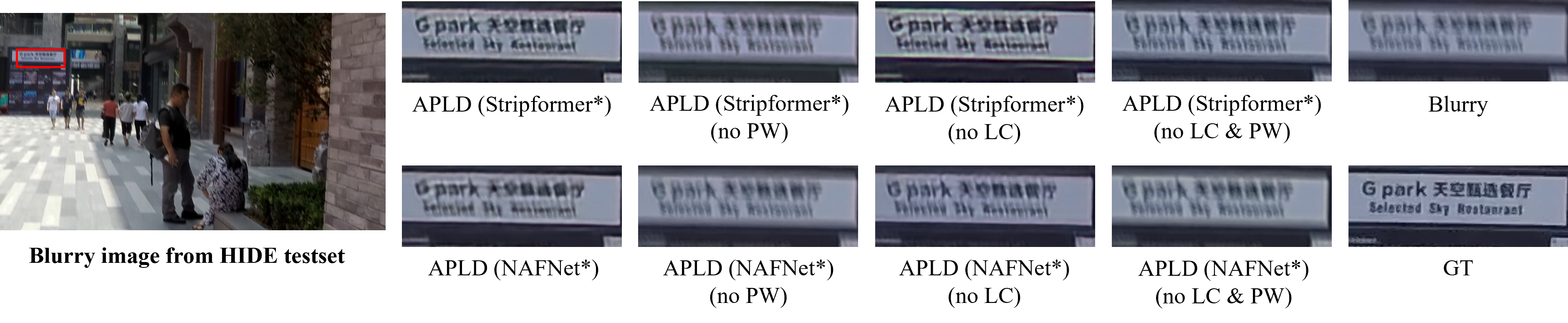}
	\caption{Visualization of Ablation Study on the HIDE Dataset. PW indicate Pretrained Weight and LC indicate Luminance Constraint.}
	\label{fig:fig18}
\end{figure}

\begin{figure}[H]
	\centering
	\includegraphics[width=1\linewidth]{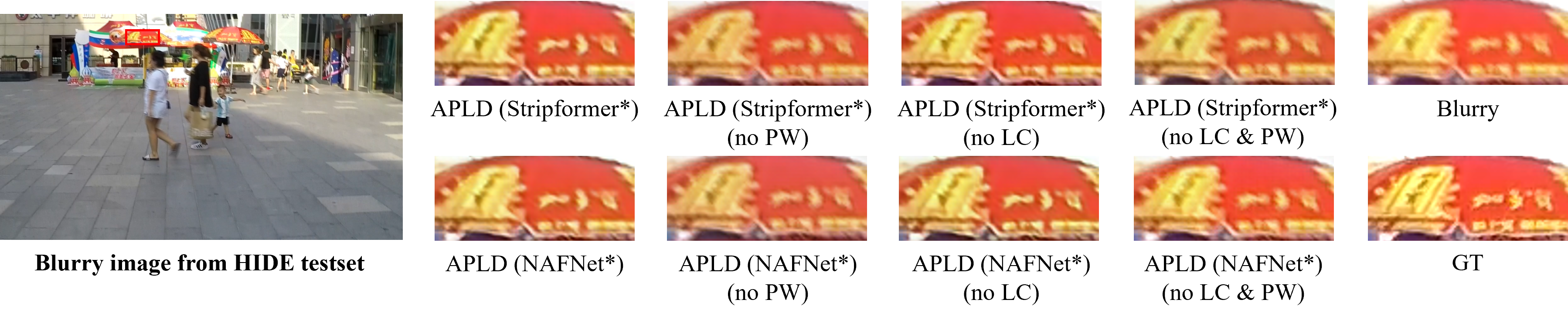}
	\caption{Visualization of Ablation Study on the HIDE Dataset. PW indicate Pretrained Weight and LC indicate Luminance Constraint.}
	\label{fig:fig19}
\end{figure}

\begin{figure}[H]
	\centering
	\includegraphics[width=0.8\linewidth]{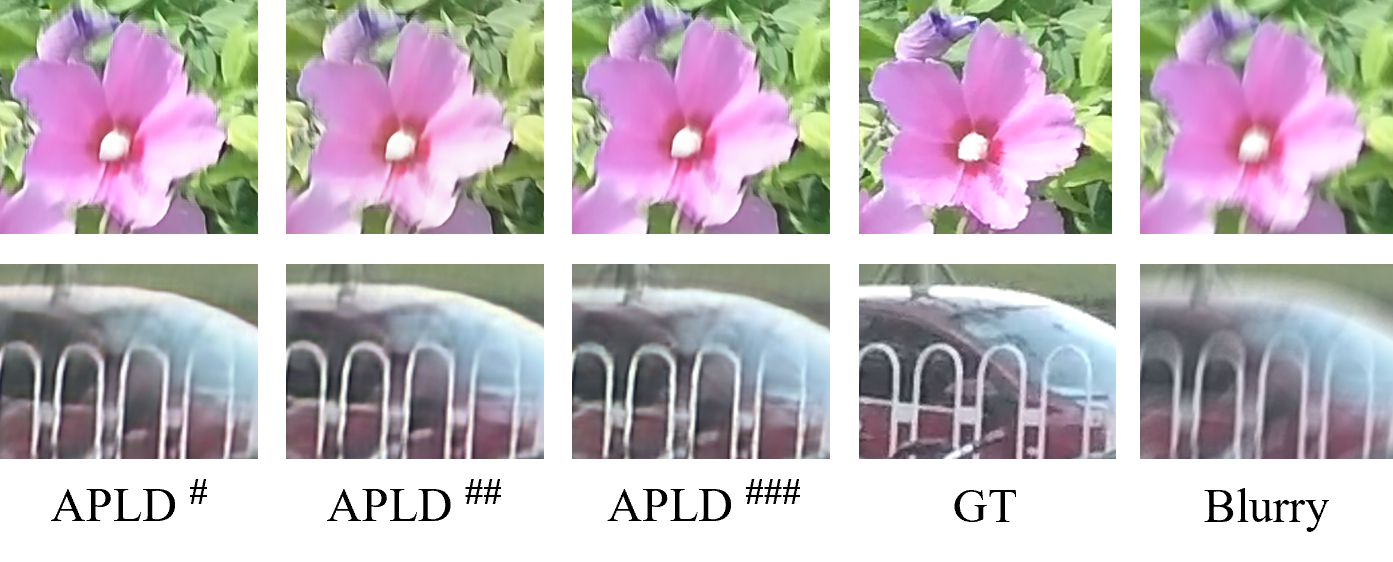}
	\caption{Visualization Under Different Teacher Model Update Frequencies based on APLD (NAFNet*). \#, \#\#, and \#\#\# denote teacher model parameter updates every iteration, every two iterations, and every three iterations, respectively. From top to bottom, the images are derived from the GoPro and the HIDE dataset.}
	\label{fig:fig20}
\end{figure}

\begin{figure}[H]
	\centering
	\includegraphics[width=0.8\linewidth]{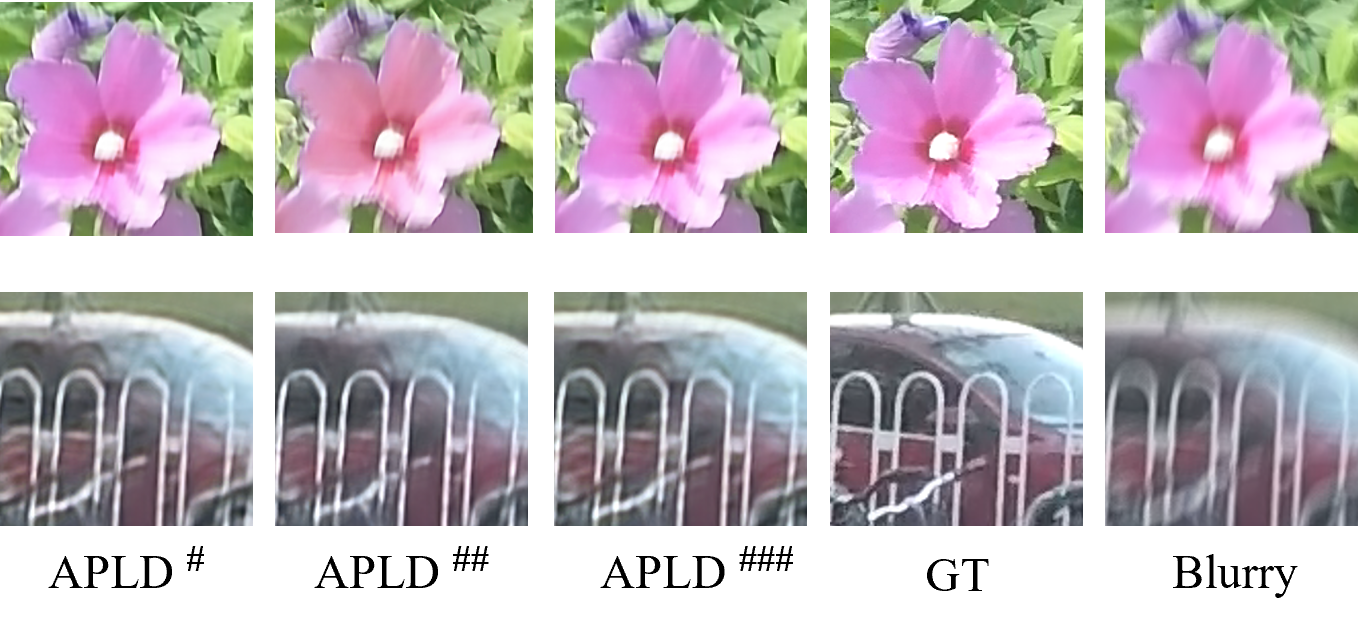}
	\caption{Visualization under different teacher model update frequencies based on PLSS-UDA (Stripformer*). \#, \#\#, and \#\#\# denote teacher model parameter updates every iteration, every two iterations, and every three iterations, respectively. From top to bottom, the images are derived from the GoPro and the HIDE dataset.}
	\label{fig:fig201}
\end{figure}

\begin{figure}[H]
	\centering
	\includegraphics[width=0.8\linewidth]{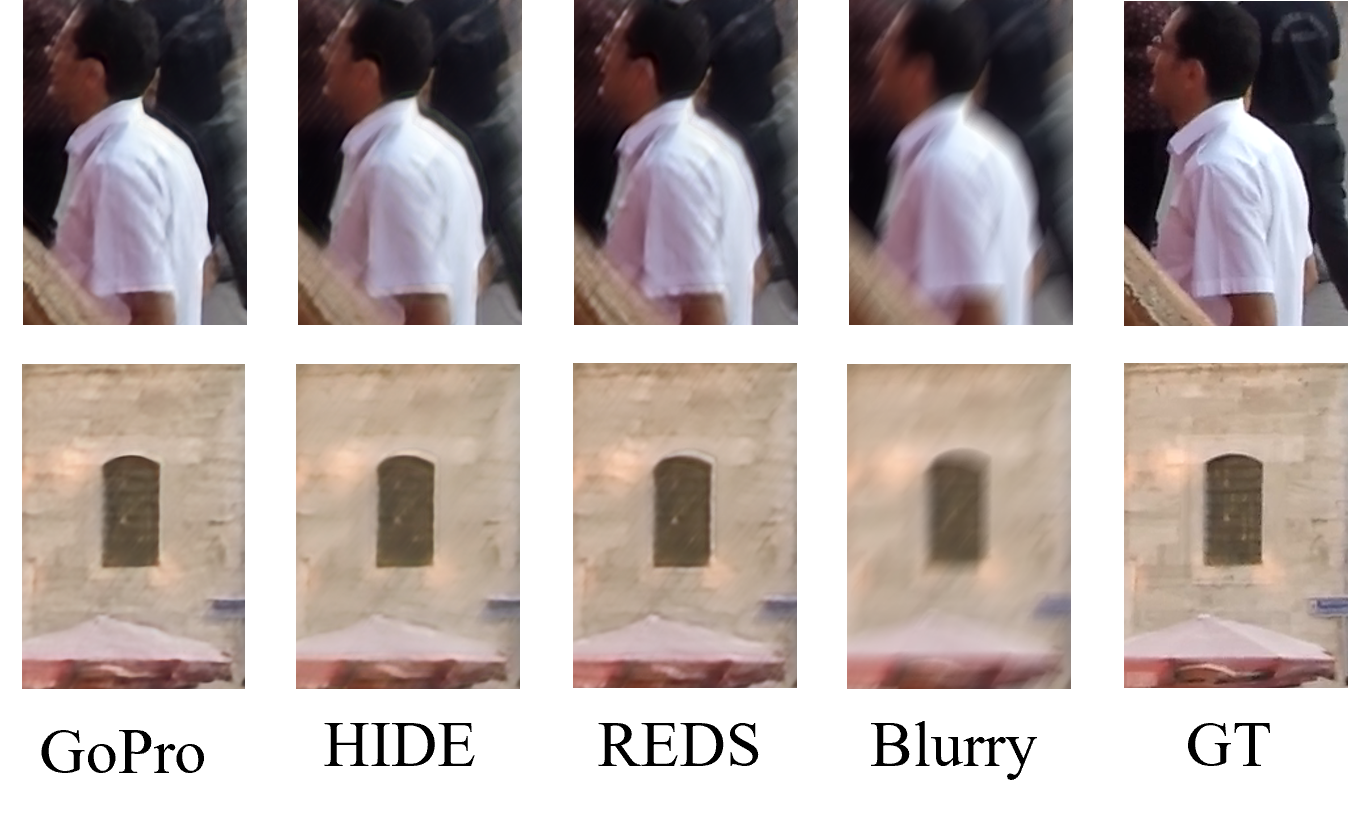}
	\caption{Visualization Under Cross-Dataset Conditions based on APLD (Stripformer*). The test image is sourced from the GoPro testset. From left to right, the training datasets are sourced from the GoPro, HIDE, and REDS datasets.}
	\label{fig:fig21}
\end{figure}

\begin{figure}[H]
	\centering
	\includegraphics[width=1\linewidth]{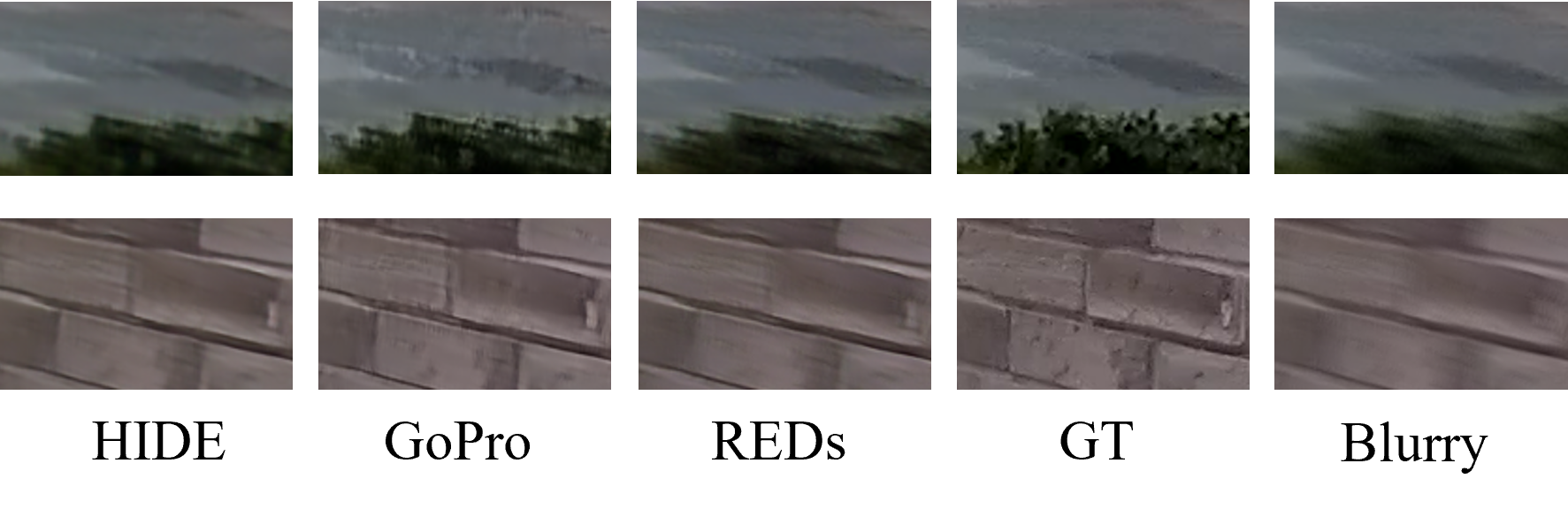}
	\caption{Visualization Under Cross-Dataset Conditions based on PLSS-UDA (NAFNet*). The test image is sourced from the HIDE testset. From left to right, the training datasets are sourced from the HIDE, GoPro, and REDS datasets.}
	\label{fig:fig211}
\end{figure}

\begin{figure}[H]
	\centering
	\includegraphics[width=0.8\linewidth]{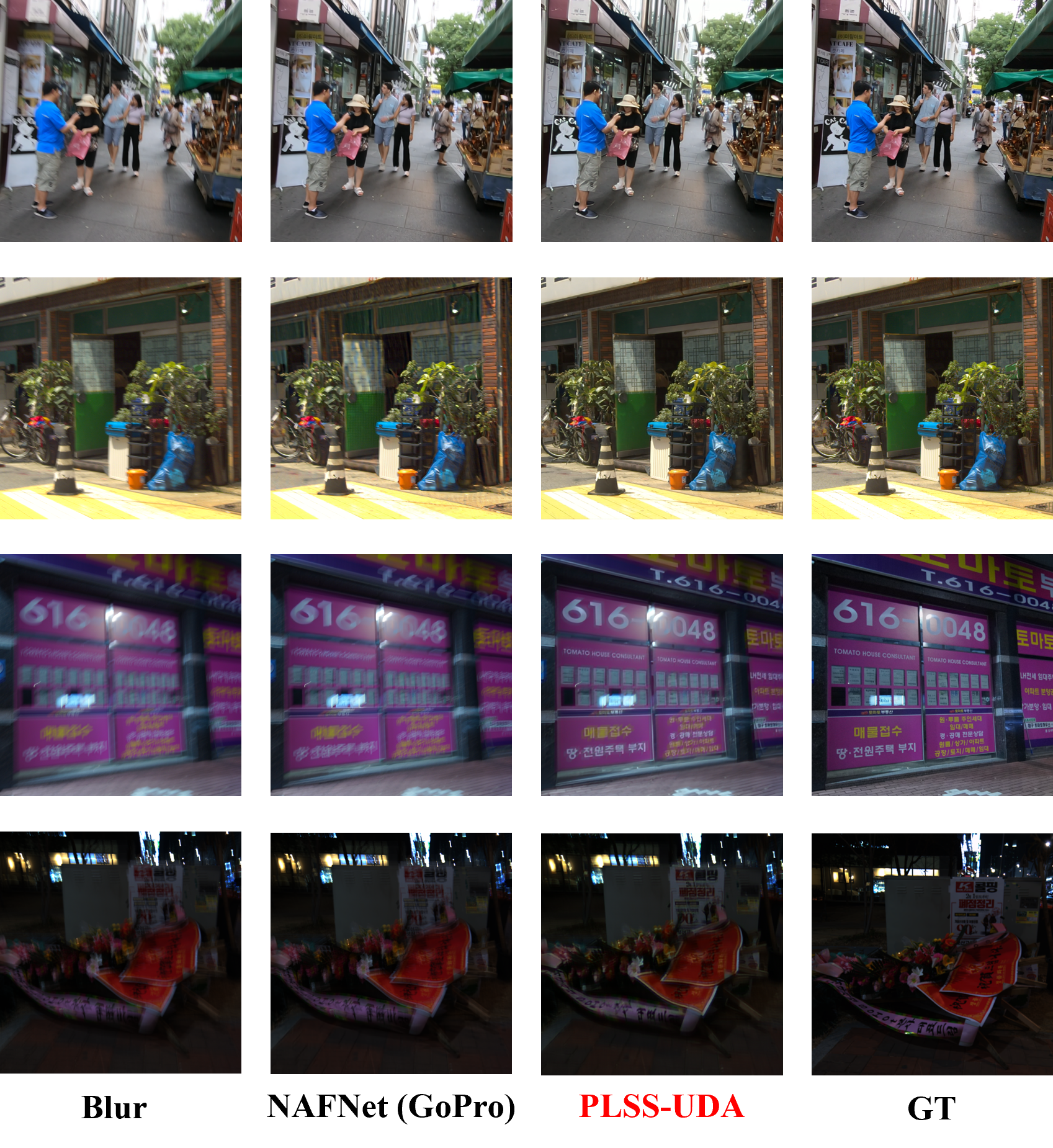}
	\caption{Visual comparisons of different deblurring methods. PLSS-UDA is the proposed method.}
	\label{fig:fig51}
\end{figure}

\fi

\end{document}